\documentclass{article}

\usepackage{microtype}
\usepackage{graphicx}
\usepackage{subcaption}
\usepackage{booktabs}
\usepackage[table]{xcolor}
\usepackage{multirow}

\usepackage{amsmath}
\usepackage{amssymb}
\usepackage{mathtools}
\usepackage{amsthm}

\usepackage{hyperref}

\usepackage[preprint]{icml2027}
\hypersetup{pdfsubject={Artificial Intelligence}}

\usepackage[capitalize,noabbrev]{cleveref}

\theoremstyle{plain}

\theoremstyle{definition}

\theoremstyle{remark}

\usepackage[textsize=tiny]{todonotes}

\icmltitlerunning{ ReThink: Hierarchical Recurrent Thinking for Autonomous Research}

\begin{document}

\twocolumn[

    \icmltitle{	ReThink: Hierarchical Recurrent Thinking for Autonomous Research}

    \icmlsetsymbol{equal}{*}

    \begin{icmlauthorlist}
        \icmlauthor{Ming Yu}{ailab}
        \icmlauthor{Zhicheng Zhang}{westlake}
        \icmlauthor{Mingfu Liang}{ailab}
        \icmlauthor{Xinyu Gu}{ailab}
        \icmlauthor{Wenjie Lou}{ailab}
        \icmlauthor{Yuqiang Li}{ailab}
        \icmlauthor{Nanqing Dong}{ailab}
        \icmlauthor{Chi Zhang}{ailab}
        \icmlauthor{Xiaosong Wang}{ailab}
        \icmlauthor{Shixiang Tang}{ailab}
        \icmlauthor{Mengdi Liu}{ICT}
        \icmlauthor{Zhangyang Gao}{ailab}
    \end{icmlauthorlist}

    \icmlaffiliation{ailab}{Shanghai AI Lab, Shanghai, China}
    \icmlaffiliation{westlake}{Westlake University, Hangzhou, China}
    \icmlaffiliation{ICT}{ Institute of Computing Technology, Beijing, China}
    \icmlcorrespondingauthor{Zhangyang Gao}{gaozhangyang@pjlab.org.cn}

    \icmlkeywords{
        Autonomous Research,
        Autonomous Model Design,
        AI Agents,
        Large Language Models
    }

    \vskip 0.3in
]

\printAffiliationsAndNotice{}


\begin{abstract}
AI-for-AI (AI4AI) systems increasingly automate model development and research decisions, yet remain largely confined to local optimization rather than fundamental methodological innovation. We attribute this limitation to two key challenges: unstructured idea generation, which hinders agents from systematically inheriting and recombining prior research insights, and inadequate reward attribution, which makes it difficult to identify and refine the decisions responsible for experimental outcomes. To address these challenges, we introduce \textbf{ReThink}, a hierarchical recurrent thinking framework for autonomous research that organizes research decisions into structured trajectories spanning five levels of abstraction: Direction, Question, Hypothesis, Mechanism, and Technique. Inspired by recurrent neural networks, ReThink instantiates each level as a Recurrent Thinking Unit (RTU) equipped with forward reasoning and backward attribution. To balance exploration and exploitation, ReThink introduces utility-guided data sampling to selectively retain and reuse informative research decisions. Experiments across multiple LLM backbones demonstrate that ReThink achieves the highest average normalized score on AI4AI-Bench, with faster research progress, higher peak performance, and competitive results on real-world scientific tasks.
\end{abstract}

\section{Introduction}
\label{sec:intro}

\begin{figure}[t]
    \centering
    \includegraphics[
        width=\columnwidth,
        trim={0.6cm 0cm 0.6cm 0cm},
        clip
    ]{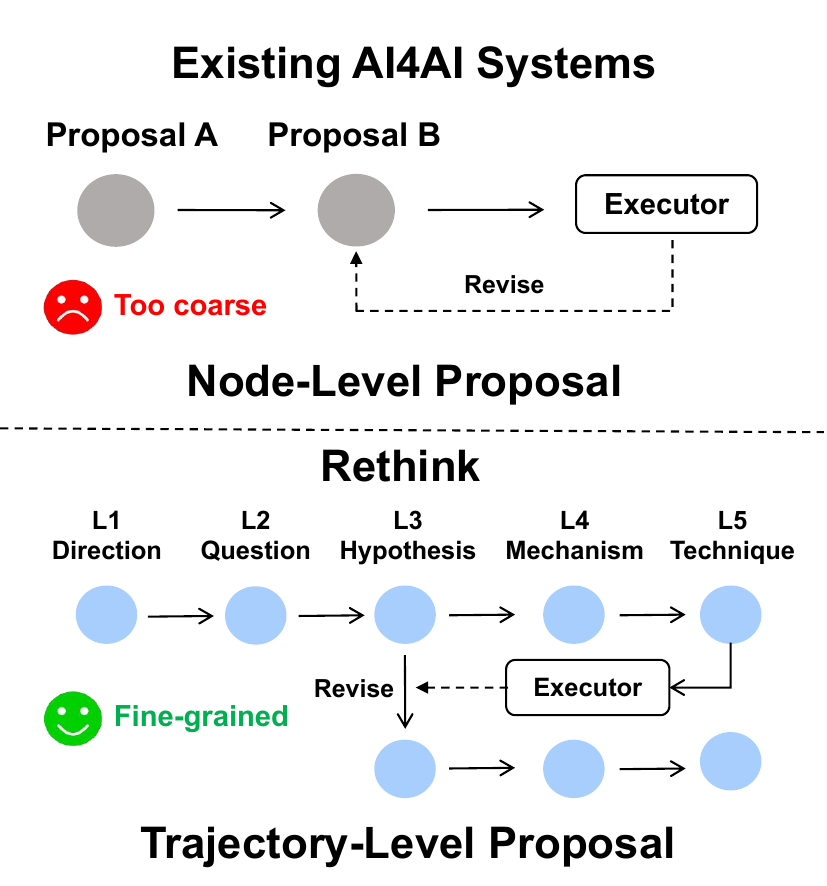}
    \caption{\textbf{Comparison between existing AI4AI systems and ReThink.} Existing systems typically operate on node-level proposals, where multiple research decisions are bundled into a single search unit. ReThink organizes these decisions into hierarchical research trajectories spanning five levels of abstraction, enabling fine-grained proposal generation, feedback attribution, and targeted refinement.}
    \label{fig:intro}
\end{figure}

What sets humans apart is not merely their ability to use tools, but their capacity to invent and refine them. Likewise, what sets AI4AI apart from conventional AI is its ability to autonomously develop and evolve its own tools. Recent research agents can propose experiments, execute them, and revise a proposal with limited human intervention~\citep{lu2024ai,schmidgall2025agent,jin2026toward,baek2025researchagent,huang2023mlagentbench,chan2025mle,wijk2024re,chen2026mlr}. However, current systems exhibit a persistent \textbf{local-improvement bias}: \textit{they spend most of their budget on tuning learning rates, schedules, augmentation strategies, and checkpoint selection rather than pursuing methodological innovation.}~\citep{chi2026ai4ai,garikaparthi2026researchgym}

This bias stems from an unstructured search space and inadequate reward attribution~\citep{chen2026mars,zhuang2026trajectories}. As illustrated in Fig.~\ref{fig:intro}, existing AI4AI systems typically operate on node-level proposals, treating each research idea as a coarse unit for generation and revision~\citep{liu2025ml,audran2025does,jiang2025aide,yamada2025ai}. When generating ideas, agents often lack structured reasoning over research decisions, making it difficult to decompose and recombine insights from prior studies into novel hypotheses and mechanisms~\citep{jin2026toward,radensky2024human,yang2025moose,sternlicht2026chimera}. When refining ideas, experimental feedback is often collapsed into a single performance score, making it difficult for agents to identify which decisions contributed to success or failure and thus favoring incremental tweaks over substantive methodological shifts~\citep{guo2026guiding,meng2026scientistone,nam2026mle,ma2026one}. Together, these limitations confine agents to local improvements within existing paradigms, rather than enabling the systematic exploration of novel research directions.

To overcome these limitations, we argue that methodological innovation should be treated as a structured, iterative reasoning process rather than a sequence of isolated trial-and-error experiments~\citep{liu2026or,jin2026toward,du2026mlevolve}. A research proposal can be represented as a hierarchical research trajectory spanning interdependent levels of abstraction, from broad research directions and problem formulations to hypotheses, mechanisms, and concrete techniques. Such a hierarchy enables agents to inherit and recombine prior insights at different levels, while tracing experimental outcomes back to the decisions that produced them. This allows agents to build on previous ideas, explore new possibilities, and systematically improve their research proposals.

Building on this insight, we propose \textbf{ReThink}, a hierarchical recurrent thinking framework for autonomous research. Inspired by recurrent neural networks~\citep{elman1990finding}, ReThink organizes scientific reasoning into five interconnected \textbf{Recurrent Thinking Units (RTUs)}, corresponding to Direction, Problem, Hypothesis, Mechanism, and Technique. Each RTU maintains a persistent memory of prior research experience and supports two complementary operations: forward reasoning, which progressively constructs research trajectories by integrating upstream decisions with accumulated scientific knowledge, and backward attribution, which traces experimental feedback to individual research decisions and updates their associated memories. Through recurrent forward-backward iterations, ReThink adaptively determines which decisions to preserve, which assumptions to revisit, and where to resume exploration, enabling targeted refinement across multiple levels of abstraction.

Beyond this network-level optimization, ReThink further introduces \textbf{utility-guided data sampling} to improve the quality of research decisions used in subsequent iterations. Inspired by operating-system resource management, this mechanism assigns utility values to research decisions and dynamically organizes them into three pools: Active, Potential, and Cold. Active decisions are consistently reused, Potential decisions remain available for selective exploration, and Cold decisions are excluded from future research. Through utility-guided scheduling and dynamic pool transitions, ReThink prioritizes high-value research decisions, preserves promising alternatives, and filters out low-value candidates, balancing exploration and exploitation to support more effective recurrent optimization.

Experiments on AI4AI-Bench \citep{chi2026ai4ai} demonstrate that ReThink consistently achieves the highest average normalized score across different LLM backbones, while exhibiting faster research progress and a higher performance ceiling. Moreover, transferring accumulated scientific knowledge to unseen tasks on MLS-Bench-Lite \citep{lyu2026mls} yields an average improvement of 7.66 points, highlighting the generalizability of learned scientific knowledge across research domains. Our main contributions are summarized as follows:

\begin{itemize}
    \item We formulate autonomous research as recurrent optimization over hierarchical research trajectories, enabling systematic exploration and refinement across multiple levels of abstraction beyond local modifications.
    \item We introduce ReThink, a hierarchical recurrent thinking framework that integrates forward reasoning, backward attribution, and utility-guided data sampling to support targeted intervention and continual accumulation of scientific knowledge.
    \item We extensively evaluate ReThink across diverse research benchmarks, real-world scientific tasks, and LLM backbones. Our experiments demonstrate its effectiveness and research efficiency, validate the contributions of its core components, and demonstrate the transferability of accumulated scientific knowledge to unseen tasks.
\end{itemize}

\section{Related Work}
\label{sec:formatting}

\noindent\textbf{Search within Predefined Spaces.} Automated machine learning (AutoML)~\citep{hutter2019automated, feurer2015efficient}, neural architecture search (NAS)~\citep{elsken2019neural, liu2018darts}, and hyperparameter optimization (HPO)~\citep{bergstra2012random, snoek2012practical} have demonstrated considerable success in automating model design and configuration. However, these approaches typically operate within predefined search spaces ~\citep{elsken2019neural,real2020automlzeroevolvingmachinelearning}, limiting their ability to reconsider the underlying research problems and hypotheses. From the perspective of ReThink, HPO and NAS primarily correspond to optimization at the technique and mechanism levels, respectively. ReThink extends the scope of optimization to higher levels of abstraction, enabling research agents to revisit problem formulations, revise scientific hypotheses, and explore alternative research directions based on experimental feedback.

\noindent\textbf{LLM Agents for Autonomous Research.} Recent advances in LLM-based research agents have enabled the automation of scientific workflows, including idea generation, experimental execution, result analysis, and manuscript preparation~\citep{lu2024ai,schmidgall2025agent, yuan2025dolphin, tang2026ai}. The AI Scientist-v2 further incorporates agentic tree search to explore alternative experimental solutions~\citep{yamada2025ai}. Meanwhile, benchmarks such as MLAgentBench~\citep{huang2023mlagentbench}, MLE-bench~\citep{chan2025mle}, and RE-Bench~\citep{wijk2024re} systematically evaluate agents' capabilities in machine learning experimentation and research engineering. ReThink distinguishes itself by organizing research decisions into hierarchical trajectories, enabling fine-grained feedback attribution and targeted refinement.

\noindent\textbf{Recursive Self-Improvement and Iterative Refinement.} Work on recursive self-improvement spans provably beneficial program rewrites~\citep{schmidhuber2007godel}, empirical search over agent code~\citep{zelikman2023self,zhang2026darwin, robeyns2025self}, and agents that revise their own research procedures~\citep{srikanth2026recursive,ahmed2026organon}. A related line of work uses feedback to refine outputs~\citep{madaan2023self, chen2024teaching} or guide future decisions through memory~\citep{shinn2023reflexion,lyu2026evoscientist, fang2026memp}. In autonomous research, Arbor organizes evidence in a persistent hypothesis tree~\citep{jin2026toward}, JANUS distills experimental feedback into reusable skills~\citep{liu2026janus}, and SAGE routes failure diagnoses to targeted interventions~\citep{ma2026one}. ReThink connects feedback attribution to memory and proposal generation across five levels of research decisions. After each research round, backward attribution updates the relevant memories and guides where to resume the search. ReThink preserves upstream decisions and regenerates the trajectory from the selected level onward.

\section{Method}

\begin{figure*}[t]
    \centering
    \includegraphics[
        width=\textwidth
    ]{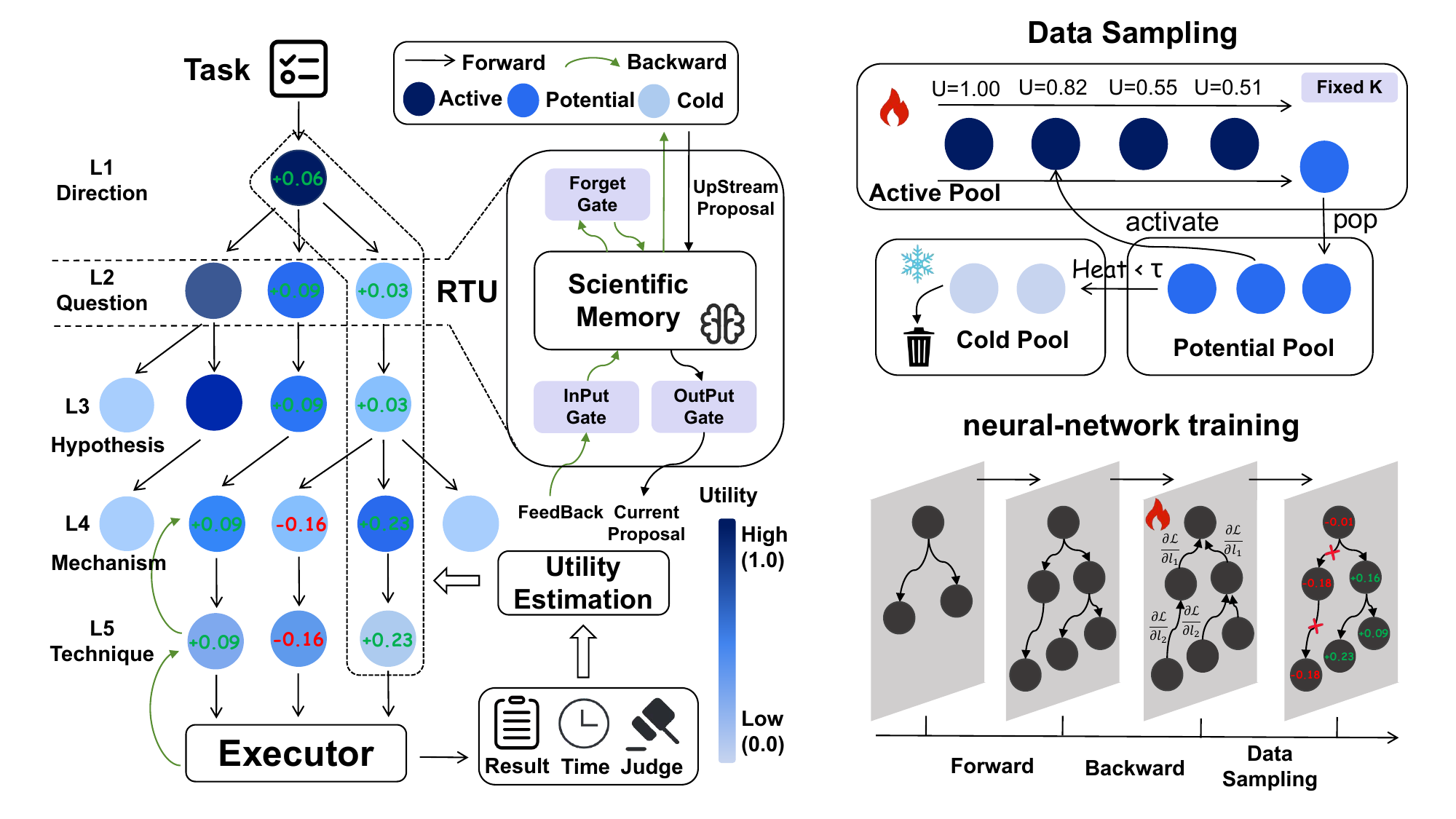}
    \caption{\textbf{Overview of ReThink.} Like neural-network training, ReThink integrates forward research reasoning, feedback-driven backward memory optimization, and utility-guided data sampling to enable continuous scientific knowledge refinement and efficient exploration of promising research directions.}
    \label{fig:framework}
\end{figure*}

\subsection{Problem Formulation}

\noindent\textbf{Recurrent Thinking Unit.}
ReThink organizes scientific reasoning into five interconnected Recurrent Thinking Units (RTUs), corresponding to five abstraction levels $\mathcal{L}=\{D,Q,H,M,T\}$: \textbf{Direction ($D$)} determines \emph{what to study}; \textbf{Question ($Q$)} specifies \emph{what to solve and measure}; \textbf{Hypothesis ($H$)} proposes \emph{what to test}; \textbf{Mechanism ($M$)} identifies \emph{what to change}; and \textbf{Technique ($T$)} determines \emph{how to implement} the proposed solution.

Inspired by LSTM \citep{graves2012long, gers2000learning}, each RTU maintains a persistent scientific memory $\mathcal{H}_t^\ell$ as its recurrent state and incorporates three functional gates: an \emph{output gate} that selects research decisions suitable for downstream propagation, an \emph{input gate} that controls the incorporation of new scientific knowledge, and a \emph{forget gate} that selectively discards or revises existing knowledge. These gates support two complementary operations: \emph{forward reasoning} and \emph{backward refinement}.

\noindent\textit{Forward Reasoning.}
Forward reasoning generates candidate research decisions by integrating upstream decisions, retrieved scientific knowledge, and the current RTU memory. The output gate selects candidates suitable for downstream RTUs:
\begin{equation}
\begin{aligned}
\mathcal{C}_t^\ell
&= \mathcal{F}^\ell(
\mathbf{x}_t^{<\ell},
\mathcal{K}_t,
\mathcal{H}_t^\ell),\\
\mathcal{O}_t^\ell
&= \mathcal{G}_{\mathrm{out}}^\ell(
\mathcal{C}_t^\ell,
\mathbf{x}_t^{<\ell},
\mathcal{H}_t^\ell),
\end{aligned}
\label{eq:rtu_forward}
\end{equation}
where $\mathcal{F}^\ell$ denotes the forward reasoning operation at level $\ell$, $\mathbf{x}_t^{<\ell}$ represents upstream research decisions, $\mathcal{K}_t$ denotes retrieved scientific knowledge, and $\mathcal{H}_t^\ell$ is the current RTU memory. $\mathcal{C}_t^\ell$ and $\mathcal{O}_t^\ell$ denote the generated and selected candidate decisions, respectively, and $\mathcal{G}_{\mathrm{out}}^\ell$ denotes the output gate.

\noindent\textit{Backward Refinement.}
Backward refinement extracts reusable scientific insights from experimental feedback. The input gate selects evidence-supported knowledge for incorporation, while the forget gate selectively discards or revises existing knowledge:
\begin{equation}
\begin{aligned}
\Delta\mathcal{H}_{t+1}^\ell
&= \mathcal{B}^\ell(
\mathcal{H}_t^\ell,
\mathcal{E}_{t+1}^\ell),\\
\mathcal{H}_{t+1}^\ell
&= \mathcal{G}_{\mathrm{forget}}^\ell\Big(
\mathcal{H}_t^\ell,
\mathcal{G}_{\mathrm{in}}^\ell(
\Delta\mathcal{H}_{t+1}^\ell,
\mathcal{H}_t^\ell,
\mathcal{E}_{t+1}^\ell),
\mathcal{E}_{t+1}^\ell
\Big),
\end{aligned}
\label{eq:rtu_backward}
\end{equation}
where $\mathcal{B}^\ell$ denotes the backward refinement operation, $\mathcal{E}_{t+1}^\ell$ represents level-specific experimental feedback, and $\Delta\mathcal{H}_{t+1}^\ell$ denotes the candidate scientific insights. $\mathcal{G}_{\mathrm{in}}^\ell$ and $\mathcal{G}_{\mathrm{forget}}^\ell$ denote the input and forget gates, respectively. The updated memory $\mathcal{H}_{t+1}^\ell$ is reused in subsequent forward reasoning, enabling recurrent scientific knowledge refinement.

\noindent\textbf{Research Trajectory.}
The interconnected RTUs progressively develop scientific decisions from abstract research ideas into executable solutions. We represent this process as a research trajectory $\xi_i$, an ordered path of research nodes spanning a subset of the five abstraction levels:
\begin{equation}
\begin{aligned}
\xi_i &\subseteq \{v_i^D,v_i^Q,v_i^H,v_i^M,v_i^T\},\\
v_i^\ell &= (x_i,u_i),
\quad \ell\in\mathcal{L}.
\end{aligned}
\label{eq:research_trajectory}
\end{equation}

Each node $v_i^\ell$ contains a scientific proposal $x_i^\ell$ and its empirical utility estimate $u_i^\ell$, when available. Each downstream decision builds upon its preceding research decisions, while partial trajectories allow research exploration to proceed without requiring all five levels to be completed.

\noindent\textbf{Research as Recurrent Optimization.}
ReThink formulates autonomous research as a recurrent optimization process like neural-network training. The interconnected RTUs act as reasoning layers, where forward propagation develops research trajectories into executable proposals, experimental execution observations provide loss-like feedback, and backward propagation refines persistent scientific memories. To ensure high-quality research experience, utility-guided data sampling selects promising research nodes for subsequent iterations, analogous to selecting informative training samples.

The recurrent research process is formulated as
\begin{equation}
\begin{aligned}
\mathcal{R}_t &= \operatorname{Forward}(
\operatorname{Sample}(\mathcal{P}_t),
\mathcal{H}_t,\mathcal{K}_t),\\
o_t &= \operatorname{Execute}(\mathcal{R}_t),\\
\mathcal{H}_{t+1} &= \operatorname{Backward}(
\mathcal{H}_t,\mathcal{R}_t,o_t),
\end{aligned}
\label{eq:research_optimization}
\end{equation}
where $\mathcal{R}_t$ denotes the generated research trajectories, $\mathcal{P}_t$ represents the pool of accumulated research nodes, $\mathcal{H}_t$ collects the persistent memories of all RTUs, $\mathcal{K}_t$ denotes retrieved scientific knowledge, and $o_t$ represents experimental observations. Through evidence-driven memory updates and utility-guided data sampling, ReThink continuously refines scientific knowledge and prioritizes valuable research experience for subsequent iterations.

\subsection{Forward-Backward Research Loop}
\label{sec:research_loop}

Inspired by neural-network training, ReThink establishes a recurrent forward-backward optimization loop. Forward propagation develops scientific decisions into executable proposals, while experimental feedback serves as a loss-like signal that drives backward propagation and memory optimization across RTUs.

\noindent\textbf{Forward Research Reasoning.}
Forward propagation proceeds sequentially across RTUs, from Direction to Technique. At each RTU, forward reasoning generates candidate decisions based on upstream proposals, retrieved scientific knowledge, and its recurrent memory. The output gate evaluates these candidates along three dimensions: consistency with upstream decisions, alignment with the current abstraction level, and scientific validity. Suitable candidates are propagated downstream, while unsuitable ones are revised or rejected. Successive RTU operations progressively construct research trajectories, whose resulting Technique-level proposals are implemented and evaluated by the executor.

\noindent\textbf{Backward Knowledge Refinement.}
Analogous to neural-network backpropagation, experimental observations provide loss-like feedback that is propagated backward through the RTUs, from Technique toward Direction. At each RTU, the feedback and downstream diagnostics are analyzed to extract level-specific scientific insights and unresolved research gaps, forming a structured diagnostic signal $\delta_t^\ell$. This signal guides a gate-based memory optimizer: the input gate incorporates evidence-supported insights, while the forget gate discards or revises outdated knowledge. The unresolved diagnostic information is then propagated to the preceding RTU, enabling memory optimization:
\begin{equation}
\mathcal{H}_{t+1}^\ell =
\operatorname{MemOpt}^\ell(
\mathcal{H}_t^\ell,\delta_t^\ell),
\label{eq:memory_optimization}
\end{equation}
where $\mathcal{H}_t^\ell$ denotes the current scientific memory of RTU $\ell$, and $\operatorname{MemOpt}^\ell$ denotes the gate-based memory optimization operation. This backward process progressively refines RTU memories while identifying research gaps across abstraction levels.

After backward propagation, the identified research gaps are compared across RTUs to determine the most critical and promising opportunity for improvement. The next forward propagation resumes directly from the corresponding RTU using its updated scientific memory, enabling targeted refinement across abstraction levels.

\subsection{Data Sampling}
\label{sec:data_sampling}

While the recurrent research loop iteratively refines scientific decisions and RTU memories, its effectiveness also depends on which research nodes are selected for subsequent rollouts. As the research graph expands, exhaustively exploring all nodes becomes inefficient, whereas repeatedly exploiting existing solutions may lead to premature convergence. To balance exploration and exploitation, ReThink introduces a utility-guided data sampling mechanism that prioritizes promising research nodes while preserving alternative directions for future exploration.

\noindent\textbf{Node Utility Evaluation.}
The executor evaluates each completed research trajectory $\xi_i$ based on empirical performance improvement, scientific utility, and execution cost. Scientific utility is assessed by an evidence-grounded LLM judge along three dimensions: Information Gain (IG), Mechanistic Insight (MI), and Exploration Potential (EP). The trajectory reward is defined as
\begin{equation}
r_i =
\alpha \Delta U_i
+
\beta \sum_{d\in\mathcal{D}}
\omega_d g_{i,d}s_{i,d}
-
\lambda \widetilde{T}_i,
\label{eq:trajectory_reward}
\end{equation}
where $\mathcal{D}=\{\mathrm{IG},\mathrm{MI},\mathrm{EP}\}$, and $\Delta U_i$ and $\widetilde{T}_i$ denote normalized performance improvement and execution cost, respectively. For each dimension $d$, the judge assigns a utility score $s_{i,d}\in[0,1]$ and an evidence-support weight $g_{i,d}\in[0,1]$. The weights $\omega_d$ and coefficients $\alpha,\beta,\lambda$ balance the reward components.

To evaluate individual research decisions, trajectory rewards are propagated equally to their constituent nodes. The empirical utility of each node is computed as the average reward of all completed trajectories containing it:
\begin{equation}
V_t(v) =
\frac{1}{N_t(v)}
\sum_{\substack{\xi_i\in\Xi_t\\v\in\xi_i}} r_i,
\label{eq:node_value}
\end{equation}
where $\Xi_t$ denotes the set of trajectories completed by step $t$, and $N_t(v)$ counts those containing node $v$. This allows shared nodes to accumulate feedback from multiple downstream experiments, while nodes without completed trajectories remain unevaluated.

\noindent\textbf{Node Pool Organization.}
To support utility-guided data sampling, ReThink organizes accumulated research nodes into three pools with distinct roles in subsequent RTU reasoning.

\noindent\textit{(1) Active Pool.} The \emph{Active Pool} contains high-utility research nodes that serve as mandatory inputs to subsequent RTU reasoning. These nodes represent empirically valuable research decisions and are consistently incorporated into the corresponding RTUs to preserve and reuse successful scientific experience. By ensuring their continued participation, the Active Pool promotes the exploitation of validated research knowledge across iterations.

\noindent\textit{(2) Potential Pool.} The \emph{Potential Pool} maintains lower-ranked or unevaluated research nodes that remain visible to RTUs but are not required for every rollout. RTUs can selectively incorporate these nodes based on the current research context, allowing alternative proposals to be reconsidered when relevant. This pool preserves research diversity and provides opportunities to explore promising directions beyond previously successful decisions.

\noindent\textit{(3) Cold Pool.} The \emph{Cold Pool} stores discarded research nodes that are no longer available to RTUs. These nodes are excluded from subsequent sampling and research rollouts, preventing persistently inactive or low-priority research experience from consuming exploration resources.

\noindent\textbf{Node Pool Transition.}
As new experimental evidence becomes available, ReThink dynamically updates node assignments based on empirical utility and usage history:
\begin{equation}
\mathcal{P}_t^{+}
=
\operatorname{Manage}(\mathcal{P}_t,V_t),
\label{eq:pool_management}
\end{equation}
where $\mathcal{P}_t$ denotes the accumulated research node pool, $\mathcal{P}_t^{+}$ represents the updated pool organization, and $V_t$ denotes the estimated node utilities. The transitions follow three rules.

\noindent\textit{(1) Active Pool to Potential Pool.} After each utility update, evaluated and non-discarded nodes are ranked by their empirical utilities, with the top-$K$ assigned to the Active Pool:
\begin{equation}
\mathcal{P}_t^{A}
=
\operatorname{TopK}_{v\in\mathcal{V}_t^{\mathrm{eval}}}
V_t(v),
\label{eq:active_pool}
\end{equation}
where $\mathcal{V}_t^{\mathrm{eval}}$ denotes the set of evaluated, non-discarded nodes. Previously active nodes that fall outside the top-$K$ are demoted to the Potential Pool, remaining accessible for selective reuse rather than being immediately discarded.

\noindent\textit{(2) Potential Pool to Active Pool.} Potential nodes can be promoted to the Active Pool when their updated empirical utilities place them among the top-$K$ candidates. Such promotion enables promising research decisions, including previously underexplored alternatives, to become mandatory inputs for subsequent RTU reasoning. Unevaluated nodes remain in the Potential Pool until sufficient experimental feedback is available to estimate their utilities.

\noindent\textit{(3) Potential Pool to Cold Pool.} To prevent indefinite accumulation of inactive nodes, ReThink evaluates Potential Pool nodes using a heat score that combines usage frequency and recency:
\begin{equation}
h_t(v)
=
\left(1+\eta\log(1+n_t(v))\right)
\exp\left(-\frac{\Delta t_v}{\mu}\right),
\label{eq:node_heat}
\end{equation}
where $n_t(v)$ counts the number of times node $v$ has been used in research rollouts, $\Delta t_v$ denotes the time since its last use, and $\eta$ and $\mu$ control the effects of usage frequency and temporal decay, respectively. Potential nodes are retained or discarded according to
\begin{equation}
v\in
\begin{cases}
\mathcal{P}_t^{P}, & h_t(v)\geq\tau,\\
\mathcal{P}_t^{C}, & h_t(v)<\tau,
\end{cases}
\quad v\notin\mathcal{P}_t^{A},
\label{eq:pool_transition}
\end{equation}
where $\tau$ is the heat threshold. Nodes transferred to the Cold Pool are permanently excluded from future sampling.

Through utility-based promotion and demotion and heat-based pruning, ReThink ensures the reuse of high-value research experience while preserving selective exploration of alternative decisions, enabling efficient data sampling across research iterations.

\section{Experiments}
\label{sec:experiments}

\begin{table*}[!t]
    \centering
    \caption{\textbf{Overall performance on AI4AI-Bench.} We report the independently evaluated results of final submissions at the end of the research process. Task-wise scores are normalized according to the benchmark protocol.}
    \label{tab:main_results}
    \small
    \setlength{\tabcolsep}{5pt}
    \renewcommand{\arraystretch}{1.15}
    \resizebox{\textwidth}{!}{
    \begin{tabular}{cccccccccccc}
        \toprule
        \multirow{2}{*}{\textbf{Method}} & \multicolumn{10}{c}{\textbf{Task-wise Normalized Scores} $\uparrow$} & \multirow{2}{*}{\textbf{Avg. Score} $\uparrow$} \\
        \cmidrule(lr){2-11}
        & OpenR1 & RAGEN & OPD & BTRM & DPO & DDPO & NPO & DiGress & Soup & OWL & \\
        \midrule
        Initial Algorithm & 0.100 & 0.100 & 0.100 & 0.100 & 0.100 & 0.100 & 0.100 & 0.100 & 0.100 & 0.100 & 0.100 \\
        \midrule
        \multicolumn{12}{l}{\textit{Backbone: DeepSeek-V4.1-Flash-1017}} \\
        AutoResearch & 0.085 & 0.106 & 0.097 & 0.092 & 0.095 & 0.097 & 0.112 & 0.097 & 0.109 & 0.100 & 0.099 \\
        AI-Scientist-v2 & 0.076 & 0.117 & 0.107 & 0.087 & 0.157 & 0.098 & 0.121 & 0.098 & 0.117 & 0.099 & 0.108 \\
        Arbor & 0.099 & \textbf{0.168} & 0.099 & 0.131 & 0.213 & \textbf{0.128} & 0.169 & 0.094 & 0.116 & 0.316 & 0.153 \\
        Claude Code & 0.090 & 0.077 & 0.097 & 0.132 & 0.096 & 0.086 & 0.154 & 0.099 & 0.136 & 0.398 & 0.137 \\
        Codex & 0.105 & 0.138 & 0.098 & 0.081 & 0.099 & 0.096 & 0.169 & 0.098 & 0.130 & 0.319 & 0.133 \\
        \rowcolor{gray!10}
        \textbf{ReThink (Ours)} & \textbf{0.124} & 0.140 & \textbf{0.111} & \textbf{0.137} & \textbf{0.285} & 0.098 & \textbf{0.195} & \textbf{0.100} & \textbf{0.137} & \textbf{0.403} & \textbf{0.173} \\
        \midrule
        \multicolumn{12}{l}{\textit{Backbone: Kimi-K3.1-Pro}} \\
        Arbor & 0.099 & 0.125 & 0.098 & 0.096 & 0.126 & \textbf{0.158} & 0.167 & 0.065 & 0.116 & 0.233 & 0.128 \\
        Codex & 0.109 & 0.151 & 0.098 & 0.094 & 0.130 & 0.105 & 0.127 & \textbf{0.099} & 0.132 & 0.330 & 0.138 \\
        \rowcolor{gray!10}
        \textbf{ReThink (Ours)} & \textbf{0.128} & \textbf{0.168} & \textbf{0.108} & \textbf{0.103} & \textbf{0.293} & 0.101 & \textbf{0.182} & 0.091 & \textbf{0.145} & \textbf{0.391} & \textbf{0.171} \\
        \midrule
        \multicolumn{12}{l}{\textit{Backbone: GPT-6.2 Sol}} \\
       Arbor & 0.093 & 0.113 & 0.108 & \textbf{0.151} & 0.229 & 0.158 & 0.179 & \textbf{0.117} & 0.108 & 0.316 & 0.157 \\
        Codex & 0.091 & 0.183 & 0.099 & 0.096 & 0.244 & 0.091 & 0.151 & 0.100 & 0.124 & 0.373 & 0.155 \\
        \rowcolor{gray!10}
        \textbf{ReThink (Ours)} & \textbf{0.121} & \textbf{0.206} & \textbf{0.124} & 0.141 & \textbf{0.323} & \textbf{0.263} & \textbf{0.181} & 0.094 & \textbf{0.157} & \textbf{0.378} & \textbf{0.199} \\
                \bottomrule
    \end{tabular}
    }

    \par\vspace{8pt}

\begin{minipage}{\textwidth}
    \centering
    \includegraphics[width=\linewidth]{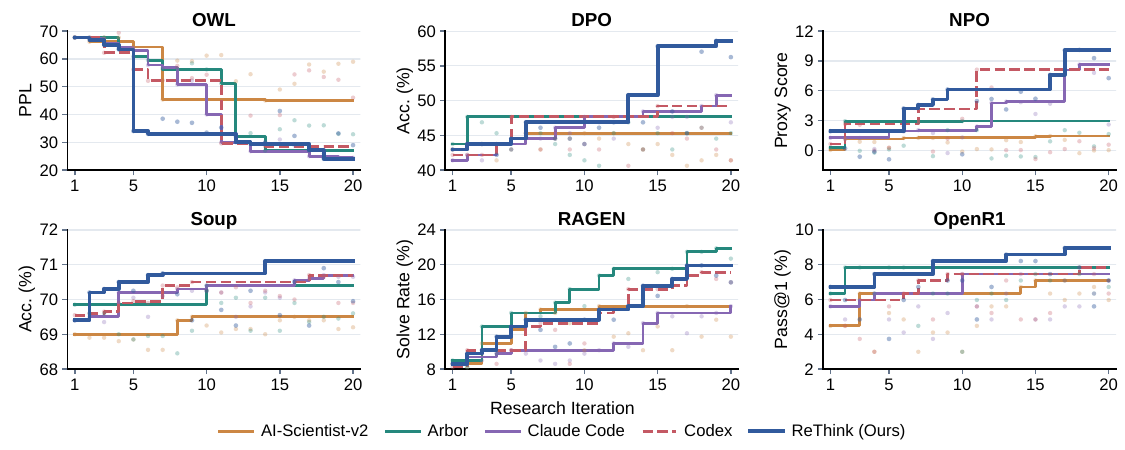}
    \captionof{figure}{Research performance over 20 iterations on six representative tasks. Step curves denote the best-so-far development performance, while translucent dots represent individual experimental results.}
    \label{fig:research_efficiency}
\end{minipage}

\end{table*}

We conduct comprehensive experiments to evaluate ReThink across diverse scientific research tasks. Beyond the quality of discovered scientific solutions, we investigate its research efficiency, the contributions of its core components, and the generalizability of accumulated scientific knowledge. Specifically, our experiments aim to answer the following research questions:

\begin{itemize}
    \item \textbf{Performance (Q1):} Can ReThink discover more effective scientific solutions than existing autonomous research systems across diverse research tasks?
    \item \textbf{Efficiency and Scalability (Q2):} Can ReThink achieve faster research improvement and a higher performance ceiling through continuous research optimization?
    \item \textbf{Ablation (Q3):} How does each core component of ReThink contribute to autonomous research performance?
    \item \textbf{Generalization (Q4):} Can the scientific knowledge accumulated through recurrent research optimization generalize to previously unseen research tasks?
\end{itemize}

\subsection{Experimental Setup}
\label{sec:experimental_setup}
\noindent\textbf{Benchmarks.} We primarily evaluate ReThink on AI4AI-Bench~\citep{chi2026ai4ai}, which comprises ten research tasks spanning distinct families of machine learning algorithms. Each task requires research agents to improve an existing algorithm within a given computational budget and validate the discovered method through an independent evaluator. To further examine ReThink's capacity for autonomous discovery in real-world scientific research, we consider two additional tasks: cellular perturbation prediction from the Virtual Cell Challenge 2025 (VCC25)~\citep{roohani2025behind}, and protein inverse folding on the CATH 4.2 dataset~\citep{sillitoe2019cath}, following the experimental protocol of PiFold~\citep{ingraham2019generative,gao2022pifold}.

\noindent\textbf{Baselines.} We compare ReThink with representative autonomous research systems, including AutoResearch~\citep{karpathy2026autoresearch}, AI-Scientist-v2~\citep{yamada2025ai}, and Arbor~\citep{jin2026toward}, as well as strong general-purpose coding agents, Claude Code~\citep{anthropic2025claude} and Codex~\citep{openai2025codex}. These baselines represent different autonomous research paradigms, ranging from iterative experimental optimization and automated scientific discovery to structured hypothesis refinement and general-purpose agentic coding.

\noindent\textbf{Metrics.} Following AI4AI-Bench (Chi et al., 2026), we report task-wise normalized scores and their arithmetic mean (Avg. Score) across ten research tasks. The normalization maps uninformative, initial, and optimal performance to 0, 0.1, and 1.0, respectively. All scores are computed from the independently evaluated final submission for each task. For cellular perturbation prediction, we follow the official VCC25 evaluation protocol~\citep{roohani2025behind} and report \textbf{Differential Expression Score (DES)}, measuring the recovery of observed differentially expressed genes; \textbf{Perturbation Discrimination Score (PDS)}, measuring perturbation identification through $L_1$ distance rankings of expression changes; and \textbf{Mean Absolute Error (MAE)}, measuring the absolute discrepancy between predicted and observed mean gene expression. For protein inverse folding, following PiFold~\citep{gao2022pifold}, we report \textbf{Median Recovery (Recovery)}, the median fraction of correctly recovered native amino acids across test proteins, and \textbf{Perplexity (PPL)}, the exponential of the average negative log-likelihood of native amino acids.

\subsection{Performance (Q1)}
\label{sec:overall_performance}

\noindent\textbf{Objective \& Setup.} We aim to investigate whether ReThink can discover more effective scientific solutions than existing autonomous research systems across diverse research domains. We primarily use DeepSeek-V4.1-Flash-1017~\citep{deepseek2026v41flash} as the backbone, supplemented by Kimi-K3.1-Pro~\citep{moonshot2026kimi} and GPT-6.2 Sol~\citep{openai2026gpt62}. The primary comparisons are conducted using the same backbone to isolate the contributions of different autonomous research frameworks, while the additional backbones are used to examine the applicability of ReThink across LLMs with different reasoning capabilities. To ensure fair comparisons, all methods operate under identical time budgets, initial research environments, accessible scientific resources, and task-specific evaluation protocols. Following the evaluation framework of AI4AI-Bench~\citep{chi2026ai4ai}, we allocate 3 hours for research exploration and up to 12 hours for final training. Final research solutions are evaluated using independent evaluators whose feedback is inaccessible during research optimization.

\noindent\textbf{Overall Performance.} Table~\ref{tab:main_results} presents the overall performance on AI4AI-Bench. We highlight three key findings. \textbf{(1) Superior research performance.} ReThink consistently achieves the highest average normalized score across all three backbones, demonstrating its effectiveness in discovering competitive scientific solutions under the same research budget. \textbf{(2) Effectiveness across diverse research tasks.} ReThink achieves the highest scores in 24 out of 30 task--backbone combinations, consistently leading on OpenR1, OPD, DPO, and Soup across all three backbones. These results demonstrate its effectiveness across diverse algorithmic research problems. \textbf{(3) Robustness across backbones.} While the strongest baseline varies across backbones, ReThink consistently ranks first in overall performance, suggesting that its hierarchical research refinement mechanism benefits autonomous research across different underlying LLMs.

\noindent\textbf{Performance on Real-World Scientific Tasks.} As shown in Table~\ref{tab:real_world_results}, ReThink achieves strong performance on both cellular perturbation prediction and protein inverse folding, demonstrating its effectiveness across diverse scientific domains.

\begin{table}[t]
    \centering
    \caption{\textbf{Performance on real-world scientific research tasks.} All methods use DeepSeek-V4.1-Flash-1017 as the backbone. Results are obtained by independently evaluating the final submissions at the end of the research process.}
    \label{tab:real_world_results}
    \small
    \setlength{\tabcolsep}{3.5pt}
    \renewcommand{\arraystretch}{1.15}
    \resizebox{\columnwidth}{!}{
        \begin{tabular}{cccccc}
        \toprule
        \multirow{2}{*}{\textbf{Method}} & \multicolumn{3}{c}{\textbf{VCC2025}} & \multicolumn{2}{c}{\textbf{Inverse Folding}} \\
        \cmidrule(lr){2-4} \cmidrule(lr){5-6}
        & DES $\uparrow$ & PDS $\uparrow$ & MAE $\downarrow$ & Median Recovery $\uparrow$ & PPL $\downarrow$ \\
        \midrule
        Initial Method & 0.16359 & 0.5140 & 0.03401 & 0.4995 & 4.7656 \\
        \midrule
        AutoResearch & 0.23809 & 0.6000 & \textbf{0.03520} & 0.5055 & 4.7622 \\
        AI-Scientist-v2 & 0.25120 & 0.6516 & 0.04585 & 0.5029 & 4.7824 \\
        Arbor & 0.25276 & 0.7032 & 0.09023 & 0.5171 & 4.6921 \\
        Claude Code & 0.25405 & 0.6684 & 0.04691 & 0.5245 & 4.3734 \\
        Codex & 0.25063 & 0.6416 & 0.04175 & 0.5150 & 4.6177 \\
        \rowcolor{gray!10}
        \textbf{ReThink (Ours)} & \textbf{0.28002} & \textbf{0.7060} & 0.04881 & \textbf{0.5344} & \textbf{4.3521} \\
        \bottomrule
    \end{tabular}
    }
\end{table}

\begin{figure*}[!t]
    \centering
    \includegraphics[width=\textwidth]{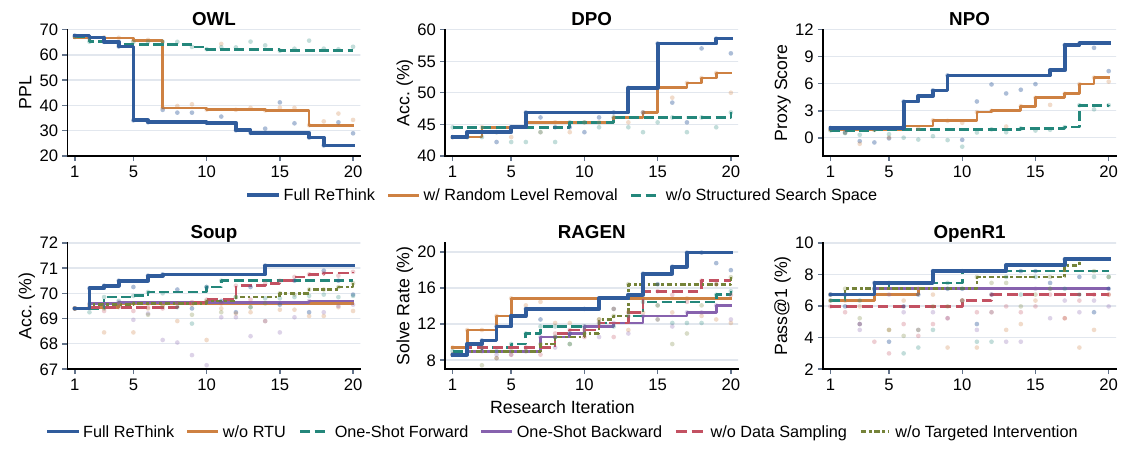}
    \caption{\textbf{Ablation results over 20 research iterations.}
    The top row examines the structured search space,
    while the bottom row examines the forward-backward research loop.
    Step curves denote the best-so-far development performance,
    and translucent dots represent individual experimental results.}
    \label{fig:ablation_curves}
\end{figure*}

\subsection{Research Efficiency and Scalability (Q2)}
\label{sec:research_efficiency}

\noindent\textbf{Objective \& Setup.} We investigate whether ReThink achieves faster research improvement and a higher performance ceiling through continuous research optimization. We select six representative tasks from AI4AI-Bench and compare ReThink with four baselines under a fixed budget of 20 research iterations using DeepSeek-V4.1-Flash-1017. We track the best-so-far development performance throughout the research process.

\noindent\textbf{Research Dynamics.} As shown in Figure~\ref{fig:research_efficiency}, ReThink achieves faster early-stage improvements on OWL, Soup, and OpenR1, indicating its ability to efficiently identify promising research directions. As research progresses, ReThink achieves substantial breakthroughs on DPO and NPO even after several baselines reach performance plateaus. Overall, ReThink achieves the strongest development performance within 20 iterations, demonstrating both efficient exploration and sustained improvement.

\subsection{Ablation Study (Q3)}
\label{sec:ablation}

\noindent\textbf{Objective \& Setup.} We investigate the contributions of the structured search space and the core components of the forward-backward research loop. We conduct two groups of ablation experiments across six representative tasks from AI4AI-Bench using DeepSeek-V4.1-Flash-1017. All variants are evaluated under a fixed budget of 20 research iterations. We report both average best-so-far and peak development performance to assess research efficiency and effectiveness.

\noindent\textbf{structured search space.} As shown in Table~\ref{tab:ablation_search_space}, Full ReThink consistently achieves the best average and peak performance across all three tasks. Randomly removing individual research levels degrades performance, while replacing the hierarchical research space with node-level proposals leads to even larger performance drops. These results highlight the importance of explicitly decomposing research decisions into multiple abstraction levels for efficient exploration and effective solution discovery.

\begin{table}[t]
    \centering
    \caption{\textbf{Ablation study on the structured search space.} Avg. denotes the mean best-so-far development score over 20 research iterations, and Best denotes the best development score achieved within the same budget.}
    \label{tab:ablation_search_space}
    \small
    \setlength{\tabcolsep}{4pt}
    \renewcommand{\arraystretch}{1.2}
    \resizebox{\columnwidth}{!}{
    \begin{tabular}{ccccccc}
        \toprule
        \multirow{2}{*}{\textbf{Variant}} & \multicolumn{2}{c}{\textbf{DPO (\%)} $\uparrow$} & \multicolumn{2}{c}{\textbf{NPO} $\uparrow$} & \multicolumn{2}{c}{\textbf{OWL} $\downarrow$} \\
        \cmidrule(lr){2-3} \cmidrule(lr){4-5} \cmidrule(lr){6-7}
        & Avg. & Best & Avg. & Best & Avg. & Best \\
        \midrule
        \rowcolor{gray!10}
        \textbf{Full ReThink} & \textbf{49.84} & \textbf{58.59} & \textbf{5.86} & \textbf{10.48} & \textbf{37.14} & \textbf{24.10} \\
        w/ Random Level Removal & 47.11 & 53.13 & 2.92 & 6.67 & 45.56 & 32.13 \\
        w/o Structured Search Space & 45.39 & 46.88 & 1.33 & 3.62 & 63.17 & 61.67 \\
        \bottomrule
    \end{tabular}
    }
\end{table}

\noindent\textbf{Forward-Backward Research Loop.} As shown in Table~\ref{tab:ablation_research_loop}, removing any core component degrades average performance across all three tasks. In particular, replacing recurrent reasoning with one-shot forward or backward passes compromises research effectiveness, highlighting the importance of progressive proposal generation and hierarchical feedback attribution. The performance drops observed without data sampling or targeted intervention further demonstrate the benefits of selectively retaining informative research experiences and adaptively revisiting upstream decisions.

\begin{table}[t]
    \centering
    \caption{\textbf{Ablation study on the forward-backward research loop.} Avg. denotes the mean best-so-far development score over 20 research iterations, and Best denotes the best development score achieved within the same budget. All scores are reported in percentages.}
    \label{tab:ablation_research_loop}
    \small
    \setlength{\tabcolsep}{4pt}
    \renewcommand{\arraystretch}{1.2}
    \resizebox{\columnwidth}{!}{
    \begin{tabular}{ccccccc}
        \toprule
        \multirow{2}{*}{\textbf{Variant}} & \multicolumn{2}{c}{\textbf{Soup} $\uparrow$} & \multicolumn{2}{c}{\textbf{RAGEN} $\uparrow$} & \multicolumn{2}{c}{\textbf{OpenR1} $\uparrow$} \\
        \cmidrule(lr){2-3} \cmidrule(lr){4-5} \cmidrule(lr){6-7}
        & Avg. & Best & Avg. & Best & Avg. & Best \\
        \midrule
        \rowcolor{gray!10}
        \textbf{Full ReThink} & \textbf{70.73} & \textbf{71.10} & \textbf{14.98} & \textbf{19.92} & \textbf{8.06} & \textbf{8.96} \\
        w/o RTU & 69.58 & 69.60 & 14.12 & 14.84 & 6.92 & 7.09 \\
        One-Shot Forward & 70.19 & 70.50 & 12.23 & 15.63 & 7.72 & 8.21 \\
        One-Shot Backward & 69.64 & 69.70 & 11.33 & 14.06 & 7.03 & 7.09 \\
        w/o Data Sampling & 70.01 & 70.85 & 12.44 & 16.80 & 6.34 & 6.72 \\
        w/o Targeted Intervention & 69.80 & 70.40 & 12.64 & 17.19 & 7.65 & 8.96 \\
        \bottomrule
    \end{tabular}
    }
\end{table}

\subsection{Generalization of Scientific Knowledge (Q4)}
\label{sec:generalization}

\noindent\textbf{Objective \& Setup.} We investigate whether the scientific knowledge accumulated through recurrent memory optimization can generalize to previously unseen research tasks. To this end, we select three out-of-distribution (OOD) tasks from MLS-Bench-Lite~\citep{lyu2026mls}, covering post-training quantization (PTQ), value-based discrete control (Discrete RL), and diffusion bridge model sampling (DBM). We compare ReThink initialized with scientific memory accumulated on AI4AI-Bench~\citep{chi2026ai4ai} against its counterpart initialized with empty memory. Both variants follow the same research procedure under identical research budgets. We report normalized task scores on a scale of 0--100 following the MLS-Bench evaluation protocol.

\begin{figure}[t]
    \centering
    \includegraphics[width=\columnwidth]{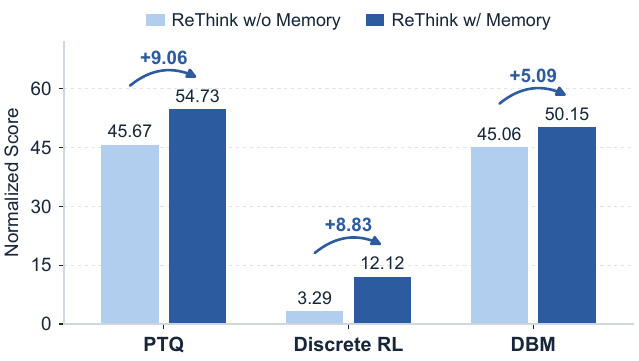}
    \caption{\textbf{Generalization of scientific knowledge.} Comparison of ReThink with and without transferred scientific memory on three OOD tasks from MLS-Bench-Lite. Arrows indicate absolute gains in normalized scores.}
    \label{fig:ood_generalization}
\end{figure}

\noindent\textbf{Results \& Analysis.} As shown in Figure~\ref{fig:ood_generalization}, transferring scientific memory consistently improves research performance across all three OOD tasks, yielding an average gain of 7.66 points. These improvements span distinct research domains with different optimization objectives and evaluation criteria, suggesting that ReThink accumulates reusable scientific knowledge that extends beyond the original tasks. The results further highlight the potential of recurrent memory optimization to support continual knowledge accumulation and cross-task transfer in autonomous research.

\section{Conclusion}
\label{sec:conclusion}

We introduce \textbf{ReThink}, a Recurrent Thinking Machine that organizes autonomous research into structured, hierarchical trajectories. Through recurrent forward-backward reasoning and utility-guided memory optimization, ReThink enables fine-grained feedback attribution and targeted refinement beyond local modifications. Experiments demonstrate its superior research performance, efficient exploration, and ability to transfer accumulated scientific knowledge to unseen tasks. Our findings highlight the potential of structured recurrent reasoning for autonomous scientific discovery.

\bibliographystyle{icml2027}

\section*{AI Disclosure Statement}

Generative AI tools assisted with literature review, manuscript polishing, experimental implementation, and preliminary discussions of experimental design and results. The authors were responsible for developing the core methodology, designing the experiments, analyzing the results, and drawing the conclusions. The authors take full responsibility for the content of this paper.

\section*{Impact Statement}

This work aims to advance autonomous scientific research by enabling systematic exploration and refinement of scientific hypotheses. Potential risks include the propagation of incorrect scientific assumptions and excessive computational resource consumption. Independent verification and human oversight remain important for practical deployment.


\bibliography{main}


\clearpage
\appendix
\onecolumn

\begin{center}
    {\LARGE\bfseries Appendix}
\end{center}

\vspace{0.5em}

\section{Analogy to Neural Network Optimization}
\label{app:neural_analogy}

ReThink draws inspiration from the iterative optimization of neural networks. Each RTU serves as a recurrent computational unit, with scientific memory acting as its persistent hidden state. Forward research progressively constructs scientific proposals, while backward research attributes experimental feedback to individual research levels. Trajectory rewards serve as optimization objectives, and identified research gaps guide targeted interventions and memory updates, analogous to the roles of gradients and optimizers. Meanwhile, utility-based node management acts as a data sampling mechanism, selectively retaining and prioritizing informative research nodes for subsequent iterations.

\section{Implementation Details}
\label{app:implementation}

\subsection{Execution Environment and Research Budgets}
\label{app:rt_execution}
\noindent\textbf{Resource Allocation.} For AI4AI-Bench \citep{chi2026ai4ai}, each worker is allocated a single NVIDIA H200 GPU. Following the benchmark's two-stage evaluation protocol, we adopt a reduced budget of 3 hours for research exploration and 12 hours for formal training. During exploration, agents iteratively propose, implement, and evaluate candidate solutions using development feedback. The selected solution is subsequently trained and independently evaluated on the held-out test set.

\noindent\textbf{Feedback and evaluation.} A proposal is implemented within the permitted files. The controller checks the scope of the changes and records a digest of the reviewed source before execution. Only measured development outcomes contribute to the search reward. We log failed executions and missing measurements separately and keep formal evaluation results out of research prompts. The iteration curves and ablations use a budget of 20 research rounds. A round can evaluate multiple branches, so equal round counts need not imply equal numbers of executions or equal token usage.

\subsection{Proposal Generation and Selection}
\label{app:rt_generation}

\noindent\textbf{Model Configuration.} We set the sampling temperature to $0.1$ and disable the optional thinking mode where supported. All research proposals are generated in a structured format, with up to three attempts allowed to ensure compliance with the predefined output schema.

\noindent\textbf{Output Gate.} At each research level, the RTU generates candidate proposals conditioned on the task objective, upstream decisions, and level-specific scientific memory. The output gate evaluates each proposal for consistency with upstream decisions, relevance to the current research level, and scientific validity.

\subsection{Reward and Hyperparameter Settings}
\label{app:rt_reward}
\noindent\textbf{Development improvement.} For a raw development score $x$, we set $q=x$ for maximization and $q=-x$ for minimization. Let $b$ be the best oriented score among valid candidates from earlier rounds. For the first valid observation, we set $b=q$. The controller measures improvement relative to this reference as
\[
\Delta U=\frac{q-b}{\max\{1,|b|,|q-b|\}}.
\]

\noindent\textbf{Evidence and cost.} For each evaluated trajectory $\xi$, the judge scores information gain (IG), mechanistic insight (MI), and exploration potential (EP). Each dimension has a score $s_d\in[0,1]$ and an evidence weight $g_d\in[0,1]$. Unsupported claims receive zero weight. With development build time $t$ in seconds, the reward is
\[
 R(\xi)=\Delta U+\frac{1}{3}\sum_{d\in\{\mathrm{IG},\mathrm{MI},\mathrm{EP}\}}g_ds_d-0.1\,\frac{t}{3600}.
\]

\subsection{Scientific Memory and Targeted Intervention}
\label{app:rt_memory}
\noindent\textbf{Utility and sampling.} A node's utility is the mean reward over its measured trajectories. We rank eligible nodes by utility and assign up to $K=20$ nodes across the entire tree to the Active pool. Each level exposes all of its Active nodes and fills any remaining slots up to a nominal width of two with Potential nodes. A level with more than two Active nodes retains all of them.

\noindent\textbf{Memory decay.} For a Potential node $v$, let $n_v$ denote its usage count and $a_v$ the number of rounds since its last use, or since creation if unused. Its heat is
\[
 h(v)=\bigl(1+\log(1+n_v)\bigr)\exp(-a_v/10).
\]
Nodes with $h(v)<0.25$ move to the Cold pool and are excluded from subsequent sampling.

\noindent\textbf{Backward diagnosis.} After evaluation, each RTU processes the evidence and unresolved issues passed from the level below it, starting at L5 and ending at L1. The input gate admits supported, nonduplicate insights. The forget gate revises or removes individual insights and closes resolved gaps. The controller records the previous versions of edited entries. These level-specific diagnoses determine what to revise even though the trajectory reward is shared across the path.

\noindent\textbf{Targeted Intervention.} ReThink prioritizes unresolved research gaps based on their estimated criticality and improvement potential. It excludes the most recently targeted gap and those with unavailable upstream decisions. The highest-priority eligible gap determines the starting point of the next research iteration, preserving upstream decisions while regenerating the selected level and all subsequent levels. If no eligible gap remains, ReThink resumes exploration from the first level.

\section{Benchmarks}
\label{app:benchmarks}

\subsection{AI4AI-Bench}
\label{app:ai4ai}

AI4AI-Bench \citep{chi2026ai4ai} comprises ten autonomous research tasks spanning reinforcement learning (OpenR1 and RAGEN), knowledge distillation (OPD), reward modeling (BTRM), preference optimization (DPO), diffusion model optimization (DDPO), machine unlearning (NPO), molecular graph generation (DiGress), model merging (Soup), and model pruning (OWL). Each task provides an initial algorithm, an executable research environment, and a predefined scope of permissible modifications. Under a fixed research budget, agents iteratively refine algorithmic solutions using feedback exclusively from development evaluations. The hidden test set remains inaccessible throughout the research process and is reserved solely for the independent evaluation of the final submitted solution.

\subsection{Cellular Perturbation Prediction}
\label{app:vcc}

We consider cellular perturbation prediction from the Virtual Cell Challenge 2025 \citep{roohani2025behind}. Given unperturbed single-cell gene expression profiles and genetic perturbation identities, the task aims to predict transcriptional responses to previously unseen perturbations. Research agents explore predictive modeling strategies to capture perturbation-induced changes in gene expression, with the discovered solutions evaluated against experimentally observed cellular responses.

\subsection{Protein Inverse Folding}
\label{app:inverse_folding}

Protein inverse folding aims to design amino acid sequences compatible with given three-dimensional protein backbone structures. Following PiFold \citep{gao2022pifold}, we adopt the CATH 4.2 dataset  with protein chains partitioned according to structural topology \citep{sillitoe2019cath}. Research agents explore improvements in structural representation learning and structure-conditioned sequence prediction. The discovered solutions are evaluated on held-out protein structures to assess their ability to recover native amino acid sequences.

\section{Metrics}
\label{app:metrics}

\subsection{AI4AI-Bench Metrics}
\label{app:ai4ai_metrics}

\noindent\textbf{Score Normalization.} Following AI4AI-Bench, we normalize heterogeneous task-specific metrics onto a common scale to enable comparisons across research tasks. Let $x$ denote the raw evaluation score and $\varphi(\cdot)$ denote a task-specific transformation that aligns the optimization direction such that higher values indicate better performance. We define three reference points corresponding to an uninformative predictor, the initial algorithm, and the task-specific optimum, denoted by $x_{\perp}$, $x_b$, and $x^*$, respectively. Their transformed values are denoted by $\varphi_{\perp}$, $\varphi_b$, and $\varphi^*$. The normalized score is computed as
\begin{equation}
\label{eq:score_normalization}
\sigma(x)=
\begin{cases}
0.1\displaystyle\frac{\varphi(x)-\varphi_{\perp}}
{\varphi_b-\varphi_{\perp}},
& \varphi(x)\leq\varphi_b,\\[10pt]
0.1+0.9\displaystyle\frac{\varphi(x)-\varphi_b}
{\varphi^*-\varphi_b},
& \varphi(x)>\varphi_b.
\end{cases}
\end{equation}
The resulting score is clipped to $[0,1]$, with the three reference points mapped to $0$, $0.1$, and $1.0$, respectively. For perplexity-based evaluation, we apply the negative logarithmic transformation $\varphi(x)=-\log x$. Submissions that fail to produce an evaluable model receive a score of zero.

\noindent\textbf{Average Score.} We aggregate the normalized scores of the final submissions across all ten research tasks using the arithmetic mean:
\begin{equation}
\label{eq:average_score}
\mathrm{Avg.\ Score}=\frac{1}{N}\sum_{i=1}^{N}\sigma_i(x_i),
\end{equation}
where $N=10$ and $x_i$ denotes the independently evaluated test score of the final submission on task $i$.

\subsection{Cellular Perturbation Prediction Metrics}
\label{app:vcc_metrics}

We evaluate cellular perturbation prediction using three complementary metrics that characterize differential gene expression, perturbation-specific discrimination, and overall prediction accuracy.

\noindent\textbf{Differential Expression Score.} DES measures the ability to recover experimentally observed differentially expressed genes. For each perturbation $k$, differentially expressed genes are identified using the Wilcoxon rank-sum test with Benjamini--Hochberg correction at a false discovery rate of $0.05$. Let $\mathcal{G}_k$ and $\widehat{\mathcal{G}}_k$ denote the observed and predicted sets of differentially expressed genes, respectively. When the predicted set is larger, only the top $|\mathcal{G}_k|$ genes ranked by absolute log fold-change are retained. DES is computed as
\begin{equation}
\label{eq:des}
\mathrm{DES}=\frac{1}{N}\sum_{k=1}^{N}
\frac{|\mathcal{G}_k\cap\widehat{\mathcal{G}}_k|}
{|\mathcal{G}_k|},
\end{equation}
where $N$ denotes the number of evaluated perturbations. Higher DES indicates better recovery of perturbation-induced expression changes.

\noindent\textbf{Perturbation Discrimination Score.} PDS measures whether predicted transcriptional responses can distinguish different perturbations. Let $\widehat{\boldsymbol{\delta}}_k$ and $\boldsymbol{\delta}_k$ denote the predicted and observed mean expression changes relative to the control condition. We compute the pairwise $L_1$ distances as
\begin{equation}
\label{eq:pds_distance}
d_{kj}=\left\|\widehat{\boldsymbol{\delta}}_k-\boldsymbol{\delta}_j\right\|_1.
\end{equation}
Let $r_k$ denote the rank of the corresponding observed perturbation among all $N$ perturbations in ascending order of distance. The overall PDS is defined as
\begin{equation}
\label{eq:pds}
\mathrm{PDS}=\frac{1}{N}\sum_{k=1}^{N}
\left(1-\frac{r_k-1}{N}\right).
\end{equation}
A higher PDS indicates more accurate identification of perturbation-specific responses.

\noindent\textbf{Mean Absolute Error.} MAE measures the average absolute discrepancy between predicted and observed mean gene expression across all evaluated perturbations and genes:
\begin{equation}
\label{eq:mae}
\mathrm{MAE}=\frac{1}{NG}\sum_{k=1}^{N}\sum_{g=1}^{G}
\left|\hat{y}_{k,g}-y_{k,g}\right|,
\end{equation}
where $G$ denotes the number of genes, and $\hat{y}_{k,g}$ and $y_{k,g}$ represent the predicted and observed mean expression of gene $g$ under perturbation $k$. Lower MAE indicates better prediction accuracy.

\subsection{Protein Inverse Folding Metrics}
\label{app:inverse_folding_metrics}

Following PiFold, we evaluate protein inverse folding using sequence recovery and perplexity to characterize the accuracy and confidence of structure-conditioned sequence prediction.

\noindent\textbf{Median Recovery.} For a protein with $L_i$ residues, sequence recovery measures the proportion of correctly predicted native amino acids. We report the median recovery across all test proteins:
\begin{equation}
\label{eq:recovery}
\mathrm{Recovery}=
\operatorname{median}_{i=1}^{N}
\left(
\frac{1}{L_i}\sum_{j=1}^{L_i}
\mathbb{I}(\hat{a}_{i,j}=a_{i,j})
\right)\times100\%,
\end{equation}
where $a_{i,j}$ and $\hat{a}_{i,j}$ denote the native and predicted amino acids at position $j$ of protein $i$, respectively. Higher recovery indicates greater agreement with native sequences.

\noindent\textbf{Perplexity.} PPL measures the predictive uncertainty of native amino acids conditioned on protein backbone structures. It is computed as the exponential of the average residue-level negative log-likelihood:
\begin{equation}
\label{eq:inverse_folding_ppl}
\mathrm{PPL}=
\exp\left(
-\frac{\sum_{i=1}^{N}\sum_{j=1}^{L_i}
\log p_{\theta}(a_{i,j}\mid\mathbf{X}_i)}
{\sum_{i=1}^{N}L_i}
\right),
\end{equation}
where $\mathbf{X}_i$ denotes the backbone structure of protein $i$. Lower perplexity indicates higher likelihood assigned to native amino acids.

\subsection{Research Efficiency Metrics}
\label{app:efficiency_metrics}

\noindent\textbf{Best-So-Far Performance.} To characterize research progress throughout autonomous optimization, we track the best development score achieved up to each research iteration. Let $s_t$ denote the development score obtained at iteration $t$. The best-so-far performance is defined as
\begin{equation}
\label{eq:best_so_far}
B_t=
\begin{cases}
\displaystyle\max_{1\leq i\leq t}s_i,
& \text{for maximization tasks},\\[6pt]
\displaystyle\min_{1\leq i\leq t}s_i,
& \text{for minimization tasks}.
\end{cases}
\end{equation}
All iteration curves are constructed exclusively from development feedback, with independent test scores reserved for final evaluation.

\noindent\textbf{Average Performance.} We measure the average best-so-far development performance over the entire research trajectory:
\begin{equation}
\label{eq:average_performance}
\mathrm{Avg.}=\frac{1}{T}\sum_{t=1}^{T}B_t,
\end{equation}
where $T=20$ denotes the research iteration budget. This metric captures both the quality of discovered solutions and how early they are obtained.

\noindent\textbf{Best Performance.} We report the best development performance achieved within the research budget:
\begin{equation}
\label{eq:best_performance}
\mathrm{Best}=B_T.
\end{equation}
Together, Avg. and Best characterize the efficiency of research optimization and the highest performance attained within a fixed iteration budget.

\section{Case Study}
\label{app:case_study}

\subsection{From Node-Level to Trajectory-Level Proposals}

\par\vspace{6pt}
\noindent
\begin{minipage}{\linewidth}
    \centering
    \includegraphics[width=0.95\linewidth,height=0.38\textheight,keepaspectratio]{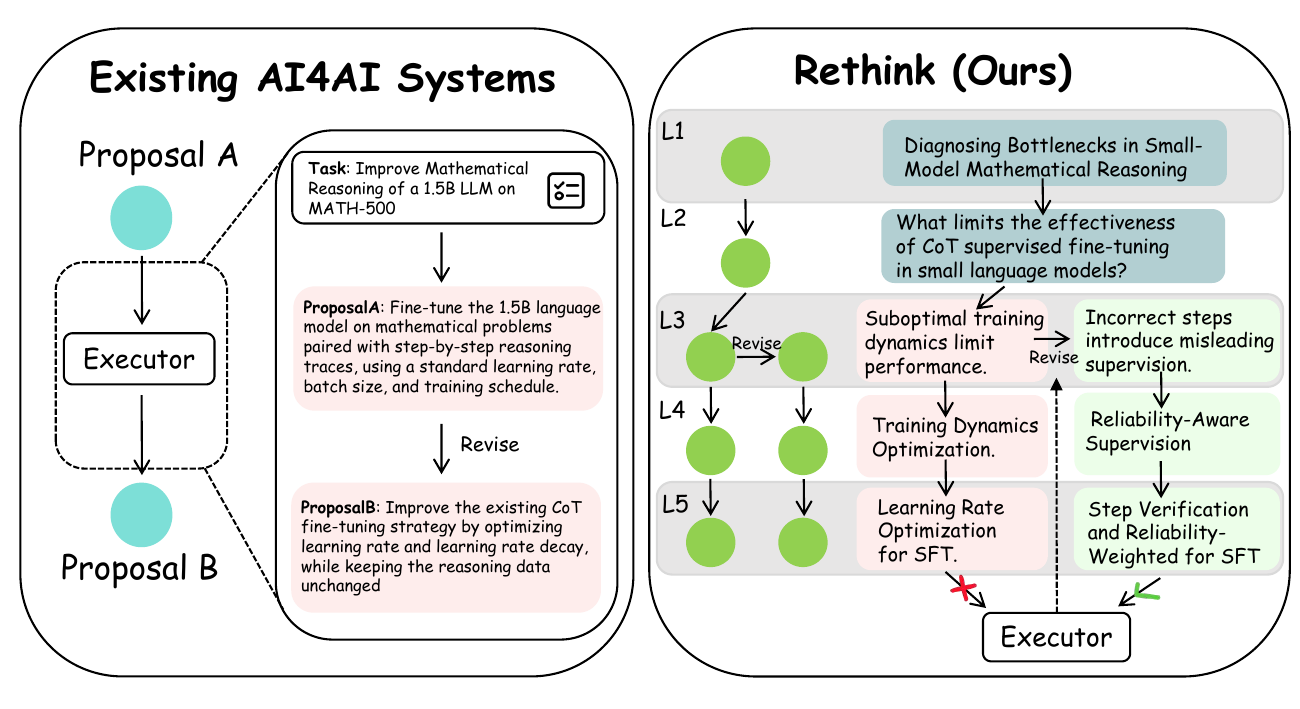}
    \captionsetup{skip=4pt,hypcap=false}
    \captionof{figure}{\textbf{Node-level versus trajectory-level research proposals.} Existing AI4AI systems typically represent a research proposal as a single node, whereas ReThink decomposes it into a structured trajectory of five hierarchical research decisions, enabling fine-grained revision.}
    \label{fig:proposal_comparison}
\end{minipage}
\par\vspace{6pt}

As illustrated in Figure~\ref{fig:proposal_comparison}, existing AI4AI systems typically optimize research proposals at the node level, treating each complete solution as a single unit of revision. In the illustrated example, successive proposals focus on adjusting learning rates and training schedules while retaining the original reasoning supervision. ReThink instead represents each proposal as a hierarchical research trajectory. By revisiting the hypothesis level (L3), ReThink shifts the research focus from suboptimal training dynamics to unreliable reasoning supervision, subsequently developing a verification-based supervision strategy while preserving upstream research decisions. This trajectory-level representation enables targeted revisions beyond local hyperparameter tuning.

\subsection{Beyond Local Refinement through Targeted Research Intervention}

We present a case study on the DPO task from AI4AI-Bench to illustrate how ReThink moves beyond local refinement by revisiting upstream research decisions in response to experimental evidence.

\par\vspace{6pt}
\noindent
\begin{minipage}{\linewidth}
    \centering
    \includegraphics[width=0.95\linewidth,height=0.42\textheight,keepaspectratio]{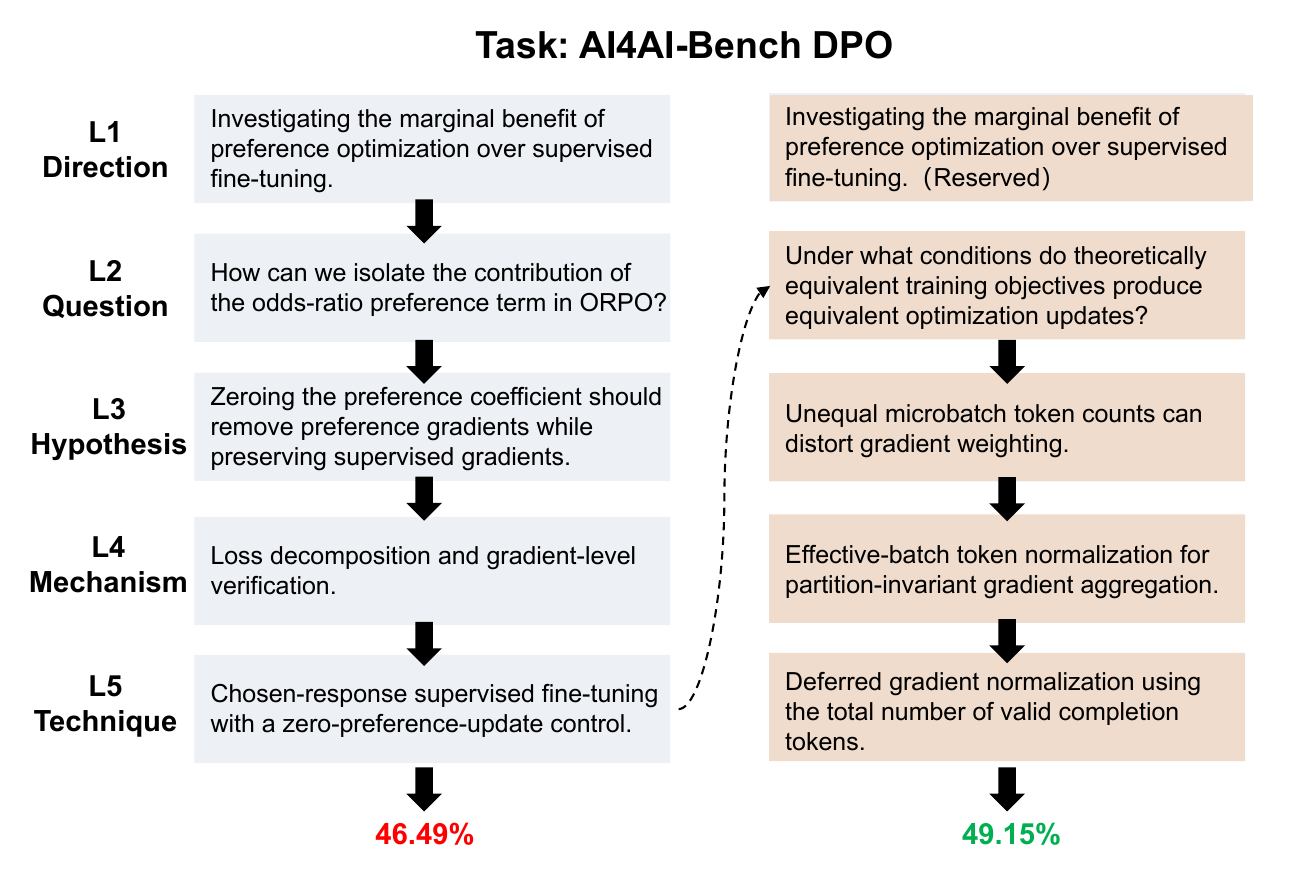}
    \captionsetup{skip=4pt,hypcap=false}
    \captionof{figure}{\textbf{Evolution of hierarchical research trajectories on DPO.} ReThink traces an unresolved research gap back to L2, preserves the original research direction at L1, and regenerates downstream proposals from L3 to L5. The dashed arrow indicates targeted intervention through backward attribution. The reported scores are retrospective best-checkpoint IFEval accuracies.}
    \label{fig:dpo_case_study}
\end{minipage}
\par\vspace{6pt}

\noindent\textbf{Initial Research Trajectory.} As illustrated in Figure~\ref{fig:dpo_case_study}, ReThink initially investigates the marginal benefit of preference optimization over supervised fine-tuning (L1). To isolate the contribution of the odds-ratio preference term in ORPO (L2), it hypothesizes that setting the preference coefficient to zero eliminates preference gradients while preserving supervised gradients (L3). This hypothesis motivates loss decomposition and gradient-level verification (L4), followed by the implementation of chosen-response supervised fine-tuning with a zero-preference-update control (L5).

\noindent\textbf{Backward Attribution.} Experimental feedback from an unselected branch exposes a limitation in the original problem formulation. Although disabling the preference term theoretically recovers the supervised objective, equivalent objectives do not necessarily produce equivalent optimization updates under different implementations. ReThink propagates this diagnostic evidence backward and identifies the unresolved gap at L2. Consequently, the research focus shifts from isolating individual loss components to investigating the conditions under which equivalent objectives yield consistent parameter updates.

\noindent\textbf{Targeted Intervention.} ReThink preserves the original research direction at L1 while reformulating the research question at L2. Guided by this revised question, it hypothesizes that unequal microbatch token counts can distort gradient weighting during accumulation (L3). This motivates effective-batch token normalization to achieve partition-invariant gradient aggregation (L4). The resulting implementation accumulates chosen-token gradients and defers normalization until the total number of valid completion tokens is available, before applying gradient clipping (L5).

\noindent\textbf{Discussion.} The revised trajectory achieves a higher best-checkpoint IFEval accuracy, increasing from 46.49\% to 49.15\%, although the longer training duration precludes attributing the improvement solely to the revised mechanism. More importantly, this case demonstrates how ReThink leverages evidence from unselected alternatives to challenge upstream assumptions, selectively preserves valid research decisions, and redirects exploration beyond local implementation refinement.

\section{Further Analysis}
\label{app:further_analysis}

\subsection{Dynamics of Hierarchical Research}
\label{app:rtu_scope}

\noindent\textbf{Objective \& Setup.} We investigate how ReThink dynamically adjusts its research scope throughout recurrent optimization. Specifically, we track the first RTU that generates a new proposal following each backward pass. Restarts at higher abstraction levels enable broader exploration, whereas restarts at lower levels preserve upstream decisions and facilitate more targeted refinement. We collect 171 verified restart decisions across nine AI4AI-Bench tasks over 20 backward passes.

\begin{figure}[htbp]
    \centering
    \includegraphics[width=\linewidth]{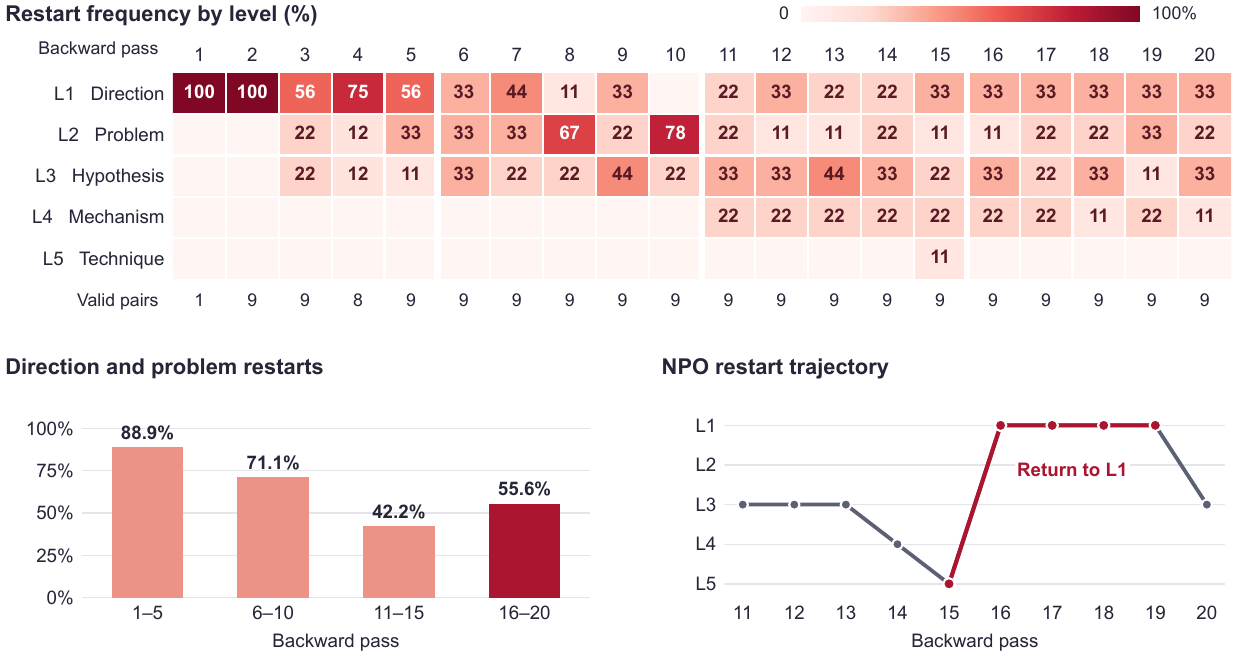}
    \caption{\textbf{Dynamics of hierarchical research in ReThink.} The heatmap illustrates the restart frequency of each RTU following successive backward passes. Darker colors indicate higher frequencies. The bottom left panel shows the proportion of restarts at L1 and L2 across research stages, while the bottom right panel illustrates the evolution of restart levels on NPO.}
    \label{fig:rtu_scope}
\end{figure}

\noindent\textbf{From Exploration to Exploitation.} As shown in Figure~\ref{fig:rtu_scope}, ReThink initially prioritizes research directions and problem formulations, with L1 and L2 accounting for 79.0\% of restart decisions during the first ten iterations. This proportion decreases to 48.9\% in the subsequent ten iterations, while the frequency of restarts at L4 and L5 increases from 0.0\% to 21.1\%. Meanwhile, the average number of preserved upstream decisions increases from 0.75 to 1.43, suggesting that ReThink progressively exploits accumulated research knowledge and increasingly focuses on downstream refinement.

\noindent\textbf{Reversible Exploration and Exploitation.} Interestingly, ReThink exhibits a reversible transition between exploration and exploitation. The proportion of restarts at L1 and L2 rebounds from 42.2\% during iterations 11--15 to 55.6\% during iterations 16--20. Moreover, all nine tasks exhibit bidirectional transitions between research levels, with seven returning from L3 or deeper to L1 or L2 at least once. For example, on NPO, ReThink successively revisits the mechanism and technique levels before returning to the research direction level. These observations illustrate how ReThink can dynamically expand its research scope after local refinement, providing a mechanism for revisiting fundamental assumptions and exploring alternative research directions.

\section{Limitations and Future Work.}
\label{sec:limitations}

Despite its promising performance, ReThink still faces several limitations. Generating and evaluating multiple candidate proposals in parallel across research levels incurs substantial token consumption, particularly as the research search space expands. Meanwhile, sequential dependencies among the five research levels introduce additional latency during both forward exploration and backward attribution. Furthermore, the reliability of LLM-based backward attribution may be affected by noisy experimental feedback and complex dependencies among research decisions, potentially resulting in inaccurate bottleneck identification and unnecessary interventions.

Future work could explore adaptive resource allocation strategies that dynamically adjust exploration breadth and depth according to research uncertainty and expected utility. Asynchronous execution and selective propagation across research levels could further reduce computational overhead and research latency. Another promising direction is to incorporate uncertainty estimation and controlled experimental verification into backward attribution, enabling more reliable identification of research bottlenecks. Beyond these improvements, we aim to investigate the long-term evolution of scientific memory across diverse research domains, allowing ReThink to continuously consolidate, refine, and transfer accumulated scientific knowledge across increasingly complex research tasks.

\end{document}